\documentclass[]{tencent_lightspeed}

\usepackage[utf8]{inputenc}
\usepackage{amsmath}
\usepackage{amsfonts}
\usepackage{amssymb}
\usepackage{booktabs}
\usepackage{tabularx}
\usepackage{multirow}
\usepackage{enumitem}
\usepackage{float}
\usepackage{algorithm}
\usepackage{algorithmic}
\usepackage[most]{tcolorbox}
\usepackage{advdate}
\usepackage{placeins}

\usepackage{graphicx}
\usepackage[table]{xcolor}

\newtcolorbox{placeholderbox}{
  enhanced,
  colback=hunyuansky!4!white,
  colframe=hunyuanblue!70!white,
  boxrule=0.5pt,
  arc=2.5mm,
  left=2mm,
  right=2mm,
  top=1.5mm,
  bottom=1.5mm
}

\definecolor{stevecolor}{HTML}{238A8D}

\title{%
  Game as Environment: Advancing Spatial Reasoning 
    \\[0.35em]%
  in VLMs with a 3D Open-World Game
}

\author[1]{Zecong Tang}
\author[2]{Qing Zong}
\author[3]{Junhao Shen}
\author[1]{Haoran Li}
\author[1]{Li Luo}
\author[1]{Xingjian Ran}

\authorbreak

\author[4]{Guozheng Li}
\author[5]{Yue Guo}
\author[5,\dagger]{Zhanqiu Zhang}
\author[6,\dagger]{Yiwen Guo}
\author[1,\dagger]{Bo Dai}

\renewcommand{\affiliationlist}{%
  \affiliationformat[1]{HKU},\quad
  \affiliationformat[2]{HKUST},\quad
  \affiliationformat[3]{CUHK},\quad
  \affiliationformat[4]{SEU},\quad
  \affiliationformat[5]{LIGHTSPEED},\quad
  \affiliationformat[6]{Independent Researcher}%
}

\contribution[\dagger]{Corresponding authors.}

\abstract{
Spatial reasoning is essential for vision--language models (VLMs) in 3D
scene understanding and embodied interaction, yet scalable data with exact 3D
ground truth and diverse geometry remains scarce.
Unlike costly real-world captures and bounded or slow 3D simulators, 3D
open-world games offer deterministic geometry and expandable indoor--outdoor
worlds via fast, low-cost rendering.
We introduce Game as Environment to test whether a low-photorealism game can
advance real-world spatial reasoning and complement real and simulated data.
Our lightweight, CPU-only Minecraft data engine integrates procedural 3D world
construction, exact geometry and visibility extraction, spatial VQA synthesis,
and verification and quality control.
On six benchmarks, 500K game examples lift 7B/8B VLMs by $12.8$--$15.5$
percentage points without regression, beating untuned models up to 72B and
matched-backbone specialists on average.
Accuracy scales log-linearly from 10K to 500K examples, with larger backbones
yielding steeper slopes and stronger transfer even at similar in-domain fit.
Ablations show transfer relies primarily on coarse 3D scene layout, occlusion
structure, and multi-view geometry rather than texture, requiring two-stage
anti-shortcut control and a frozen visual front end to avoid domain drift.
In joint training, game data acts as a geometric multiplier alongside retained
real images, raising MindCube to $85.0\%$, and adds scene diversity to overcome
indoor-simulator overfitting, reaching $83.7\%$ on SAT-Real.
These results establish Game as Environment as a verifiable, scalable, and
complementary paradigm for VLM spatial reasoning.
}

\checkdata[Project Page]{\url{https://github.com/zecongtang0410/Game-as-Environment}}

\begin{document}

\maintextgeometry

\vspace*{\dimexpr-16mm-\topskip-\parskip\relax}

\maketitle

\section{Introduction}

Spatial intelligence is the capacity to perceive 3D structure from visual
observations, maintain coherent internal representations across viewpoints, and
reason about geometric relations and
transformations~\citep{shepard1971mental,gardner1983frames,yang2025thinking}.
Despite rapid progress in general visual understanding and grounding,
vision--language models (VLMs) still struggle with 3D object--object relations,
multi-view spatial integration, and inferring camera and object motion from
multi-frame
observations~\citep{liu2023visual,tong2024cambrian,fu2024blink,ma20253dsrbench,ray2025sat,wang2025mindcube,yang2026mmsi}.
A central bottleneck is the scarcity of large-scale data combining exact 3D
ground truth with broad geometric diversity.
Real-world datasets offer authentic appearance and rich semantics, yet are
costly to scale and suffer from sensor, reconstruction, or pseudo-labeling
noise~\citep{dai2017scannet,baruch2021arkitscenes,yeshwanth2023scannetpp,chen2024spatialvlm}.
Conversely, 3D simulators supply programmatic ground truth and controllable
viewpoints, but remain constrained by bounded layouts, finite assets, or costly
rendering~\citep{savva2019habitat,gan2021threedworld,raistrick2023infinigen}.

Although widely studied as an embodied-agent testbed, the 3D open-world game
Minecraft remains largely unexplored for spatial data
generation~\citep{guss2019minerl,fan2022minedojo,baker2022vpt,tang2026histeve}.
Compared with indoor robotics simulators, it procedurally creates expansive
indoor, outdoor, and cross-space worlds beyond closed rooms and room-scale
layouts~\citep{kolve2017ai2thor,shen2021igibson,deitke2022procthor}.
Unlike offline procedural renderers, it enables real-time state queries and
fast multi-world synthesis via lightweight
rasterization~\citep{greff2022kubric,raistrick2023infinigen,johnson2016malmo}.
Relative to neural world models, it guarantees deterministic geometry and exact
ground truth rather than unverifiable
rollouts~\citep{ha2018world,bruce2024genie,agarwal2025cosmos}.
Yet whether these engine advantages translate into effective spatial
supervision for real-world VLMs hinges on two questions.
First, despite low-photorealism rendering, can a 3D open-world game serve as a
scalable training source for real-world spatial reasoning?
Second, alongside existing real-world and simulated datasets, can it provide
complementary supervision that pushes performance beyond pure real or simulated
training?

For the first question, our lightweight, CPU-only Minecraft data engine turns
independent procedural worlds into verified single-view and multi-view spatial
VQA with exact ground truth~\citep{cai2024minestudio}.
Trained solely on 500K game examples, Qwen2.5-VL-7B and Qwen3-VL-8B gain
$15.5$ and $12.8$ percentage points across six benchmarks without regression,
beating untuned VLMs up to 72B and matched specialists on
average~\citep{bai2025qwen25vl,qwen2025qwen3vl,cai2026sensenovasi}.
Gains concentrate on viewpoint transformations, multi-view modeling, and 3D
orientation, addressing deficits that pre-training and parameter scaling rarely
close.
Across two generations of 3B--8B backbones, scaling from 10K to 500K gives
log-linear transfer with $R^2=0.96\text{--}0.99$ and steeper slopes on larger
models, pointing to transferable 3D learning rather than format fitting.
In ablations, unfreezing the visual modules overwrites pre-trained perception
and drops accuracy below the base model, whereas keeping them frozen with
anti-shortcut filtering preserves gains even at $1/16\times$ pixels.

For the second question, joint training shows that open-world game data
complements real and simulated data in different ways.
On MindCube, game data cannot replace scarce real photographs one-for-one
because halving the real split reduces coverage of real layouts and camera
patterns, dropping accuracy below the $78.3\%$ real-only
baseline~\citep{wang2025mindcube}.
When all real images are kept for in-domain grounding, scaling game data adds
dense multi-view coverage and raises accuracy monotonically to $85.0\%$,
especially on layout-heavy queries.
On SAT, pure indoor-simulator training saturates SAT-Synth yet overfits
confined rooms and repetitive assets, dropping SAT-Real below the untuned
base~\citep{ray2025sat}.
Joint training combines controllable room dynamics with broad indoor--outdoor
geometry and viewpoints, beating either alone on SAT-Real under equal budget
and reaching $83.7\%$ in full pooling without losing synthetic accuracy.

The main contributions of this work are summarized as follows:
\begin{itemize}
    \item \textbf{Game as Environment.}
    We turn a 3D open-world game into a lightweight, CPU-only data engine that
    avoids costly real-world capture and heavy rendering, offering
    deterministic geometry, procedurally expandable indoor--outdoor worlds, and
    balanced, verified spatial VQA.

    \item \textbf{Scalable real-world transfer.}
    We show exact 3D geometry rather than photorealism drives transfer: game
    data lifts six benchmarks without regression, beats specialists and larger
    untuned VLMs on average, and scales log-linearly with steeper slopes on
    larger models.

    \item \textbf{Complementarity with real and simulated data.}
    We show that with real images, game data acts as a geometric multiplier
    expanding multi-view coverage beyond real-only training, while with indoor
    simulators, scene diversity overcomes overfitting for stronger real
    transfer.
\end{itemize}

\section{Related Work}

\subsection{Spatial Reasoning in VLMs}
Spatial reasoning allows VLMs to ground visual observations in 3D space,
supporting embodied navigation, robotic manipulation, and physical scene
interaction~\citep{driess2023palme,brohan2023rt2,yang2026cambrians}.
Despite strong 2D recognition, current VLMs still struggle on spatial tasks
such as 3D geometric perception, multi-view perspective integration, and
dynamic spatial
reasoning~\citep{liu2023vsr,kamath2023whats,ma2023sqa3d,yang2025thinking,yang2026mmsi}.
Prior work improves these abilities by injecting 3D positional encodings and
geometric priors into visual features, or by using visual drawing and spatially
guided reinforcement
learning~\citep{hong20233dllm,zhu2025llava3d,zheng2025video3dllm,wu2025spatialmllm,wu2025vilasr,ouyang2025spacer}.
Training data is equally critical, and real-world efforts turn scanned scenes
into 3D QA or pseudo-label web images with depth models, though coverage often
skews toward static indoor rooms and inherits annotation or depth
errors~\citep{azuma2022scanqa,chen2024spatialvlm,cheng2024spatialrgpt,cai2026sensenovasi}.
Synthetic efforts instead draw on artist-built scenes, indoor simulators,
procedural renderers, or generative world models, yet still face limited 3D
assets, slow rendering, or unverifiable 3D
geometry~\citep{roberts2021hypersim,raistrick2024infinigen,ray2025sat,yang2024unisim,bar2025navigation}.
Combining reliable multi-view reasoning and scalable supervision across 
diverse real-world scenes remains an open challenge.

\begin{figure*}[t]
\centering
\includegraphics[width=\textwidth]{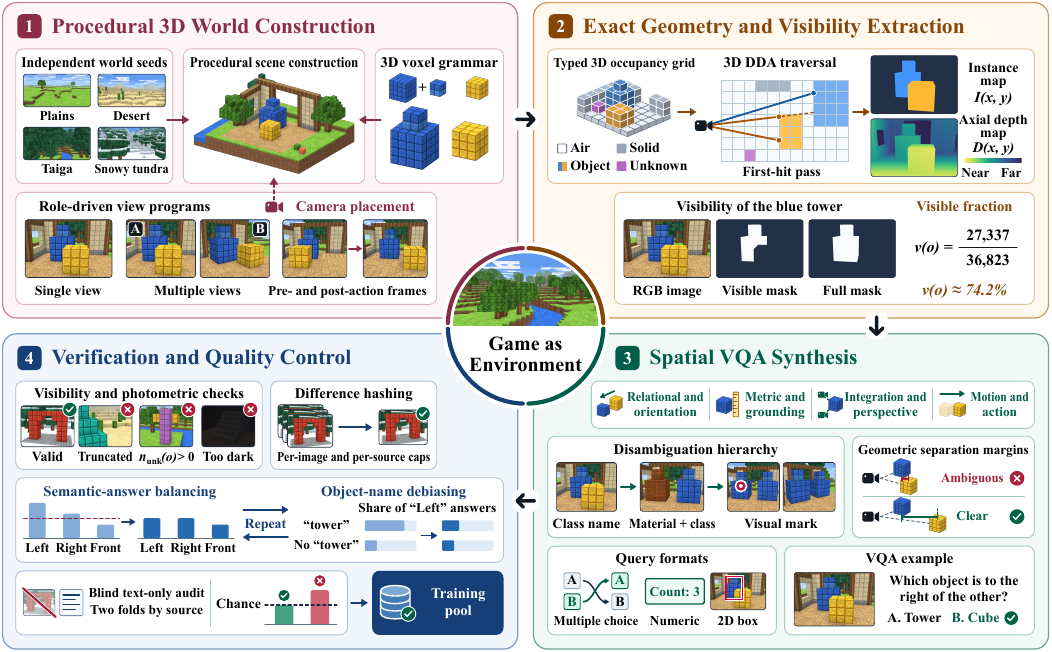}
\caption{Overview of our open-world spatial data engine. Each 3D world moves clockwise through four stages: (1) procedural world construction and camera capture, (2) exact 3D DDA geometry and visibility, (3) disambiguated spatial VQA synthesis, and (4) verification, two-stage anti-shortcut control, and blind auditing.}
\label{fig:pipeline}
\end{figure*}

\subsection{Games as AI Environments}
Games provide controllable states and rich interaction mechanics, supporting
sequential decision research from classical board games to deep reinforcement
learning~\citep{campbell2002deep,mnih2015human,silver2016mastering,vinyals2019grandmaster}.
Earlier vision work extracted dense labels such as segmentation, depth, and
optical flow from commercial games and engines to lower annotation costs for 2D
perception~\citep{ros2016synthia,richter2016playing,richter2017playing,qiu2017unrealcv}.
More recently, verifiable-reward reinforcement learning has used simple games
such as blackjack, snake, and Sokoban to strengthen reasoning and multi-turn
planning in LLMs and
VLMs~\citep{zhai2024rl4vlm,wang2025ragen,wang2025vagen,tong2026gamerl}.
In 3D virtual worlds and especially Minecraft, embodied AI research studies
tasks such as visuomotor control, open-ended planning, and native-interface
gameplay~\citep{lifshitz2023steve1,wang2024voyager,raad2024sima,cai2025rocket1,li2025jarvisvla,tang2026histeve}.
Yet early game datasets focus on 2D pixel prediction, toy-game RL relies on
discrete grids without 3D camera geometry, and embodied agents optimize in-game
control.
The broader potential of 3D games as visual environments for foundation-model
training therefore remains underexplored, particularly for spatial reasoning
that transfers to real scenes and complements existing data.

\section{Methodology}

\subsection{Open-World Game Spatial Data Engine}

We turn Minecraft into a lightweight, automated spatial data engine that
converts independent 3D worlds into verified VQA examples on CPUs without GPUs
or manual labeling.
As illustrated in Figure~\ref{fig:pipeline}, each world passes through four
stages: procedural 3D world construction, exact geometry and visibility
extraction, spatial VQA synthesis, and verification and quality control.

\subsubsection{Procedural 3D World Construction}
To broaden scene and background diversity beyond repetitive synthetic rooms, our
engine starts each scene from an independent world seed across varied
natural biomes such as plains, desert, taiga, and snowy
tundra~\citep{cai2024minestudio}.
Before placing any structure, it inspects local terrain elevation and water
boundaries to find a contiguous footprint within a bounded relief budget, then
grounds the floor onto real terrain with level-lift or cut-and-fill foundations
rather than floating platforms.
Alongside pure natural landscapes, it procedurally generates indoor, outdoor,
and cross-space layouts from parameterized floor plans with interior
partitions, doorways, and open or enclosed perimeters, introducing varied room
topologies and natural occlusion patterns.
To avoid overfitting to a small fixed asset library, task objects are built
from a composable 3D voxel grammar combining geometric primitives, structural
modifiers, and varied surface materials.
Each object is assigned an explicit intrinsic front axis so orientation queries
remain well defined, and collision-free placement rules further create
structured relations such as support, stacking, and contact.

Once a scene and its objects are built, camera placement and scene transitions
follow role-driven view programs so that captured frames reliably contain the
geometric evidence needed for downstream queries.
For static and multi-view scenes, the engine combines bounding-sphere framing
of target objects with seeded viewpoint grids to place collision-free cameras,
covering views such as joint multi-object shots, cross-room portals, and
registered orthogonal rings.
For dynamic scenes, it executes controlled camera translations, rotations, and
multi-segment routes across rooms and terrain, and applies voxel-level object
shifts or rigid rotations with matched pre- and post-action frames.
All frames are captured under calibrated lighting and a fixed daytime sky to
maintain consistent visual legibility across static, multi-view, and dynamic
sequences within each deterministic world.

\subsubsection{Exact Geometry and Visibility Extraction}
Because terrain generation or dynamic edits can cause realized blocks to differ
from planned specifications, the engine reads back the live voxel volume before
capture and checks cell-by-cell consistency.
This readback builds a typed 3D occupancy grid $\mathcal{G}$ over the queried
volume, labeling each cell as empty air, a known opaque solid, a task-object
instance $c_o$, or an unknown code $c_{\mathrm{unk}}$ for unmodeled blocks so
irregular foliage or thin terrain cover is never mistaken for clear space.
For each $W \times H$ frame with zero-roll camera pose $(\mathbf{e}, \phi, \theta)$
and vertical field of view $\alpha$, every pixel center $(x, y)$ with
$x \in \{\tfrac{1}{2}, \dots, W - \tfrac{1}{2}\}$ and
$y \in \{\tfrac{1}{2}, \dots, H - \tfrac{1}{2}\}$ defines an exact ray in the
orthonormal camera basis $(\mathbf{r}, \mathbf{u}, \mathbf{f})$:
\begin{equation}
\mathbf{d}(x, y) = \mathbf{f} + \frac{x - W/2}{f_{\ell}}\,\mathbf{r} + \frac{H/2 - y}{f_{\ell}}\,\mathbf{u},
\qquad
f_{\ell} = \frac{H}{2\tan(\alpha / 2)}.
\label{eq:camera_ray}
\end{equation}
Since $\mathbf{d}(x, y)\cdot\mathbf{f} = 1$, any ray parameter along
$\mathbf{e} + t\,\mathbf{d}(x, y)$ directly equals axial depth along the optical
axis $\mathbf{f}$.
Combined with each object's verified voxel set, 3D bounding box, and intrinsic
front axis, this representation provides exact transforms across world,
camera-egocentric, and object-intrinsic frames without sensor or reconstruction
noise.

Exact 3D coordinates alone, however, do not guarantee that an object is visible
or unambiguous in a 2D image.
To align 3D geometry with each rendered frame, the engine casts every ray
$\mathbf{d}(x, y)$ from $\mathbf{e}$ through $\mathcal{G}$ via exact 3D Digital
Differential Analyzer traversal.
This first-hit pass records a per-pixel instance map $I(x, y)$ and axial depth
map $D(x, y)$, assigning $c_{\mathrm{unk}}$ whenever a ray hits an exact voxel
edge or corner tie.
To quantify occlusion without editing or re-rendering the world, the engine
runs an isolated amodal pass for each object $o$ on its own voxels within the
same grid frame, obtaining its unoccluded in-frame mask
$\mathcal{M}_{\mathrm{full}}(o)$ alongside the visible mask
$\mathcal{M}_{\mathrm{vis}}(o) = \{(x, y) : I(x, y) = c_o\} \subseteq
\mathcal{M}_{\mathrm{full}}(o)$.
For any object projecting into the frame with $|\mathcal{M}_{\mathrm{full}}(o)|
> 0$, these masks yield the in-frame visible fraction and unknown-occluder
pixel count:
\begin{equation}
v(o) = \frac{|\mathcal{M}_{\mathrm{vis}}(o)|}{|\mathcal{M}_{\mathrm{full}}(o)|},
\qquad
n_{\mathrm{unk}}(o) = \bigl|\{(x, y) \in \mathcal{M}_{\mathrm{full}}(o) : I(x, y) = c_{\mathrm{unk}}\}\bigr|.
\label{eq:visibility_occlusion}
\end{equation}
From these masks and verified 3D boxes, the engine also computes 2D bounding
boxes, eroded interior surface points, frustum truncation flags, and
viewpoint-dependent front-face legibility for orientation queries.

\subsubsection{Spatial VQA Synthesis}
\label{sec:vqa_synthesis}
From the verified world states and visibility maps, the engine synthesizes
single-view, multi-view, and multi-frame spatial queries across four balanced
capability groups.
For static scenes, relational and orientation tasks cover 3D directions between
objects and rooms and intrinsic facing, while metric and grounding tasks cover
depth and size ratios, counting, localization, and occlusion.
Across multiple views, integration and perspective tasks require matching
surfaces between frames, inferring occluded layouts from partial observations,
and reasoning from imagined observers or compass chains.
For dynamic scenes, motion and action tasks evaluate camera translation and
rotation, object motion, multi-frame trajectory order, and counterfactual
action consequences.
Full family definitions and template breakdowns appear in
Appendix~\ref{app:dataset}.

To ensure each query has a unique, visually grounded answer, target referencing
follows a strict disambiguation hierarchy.
An object is named by its class only when it is unique in the scene and
distinct from surrounding architecture, background blocks, and overlapping
material names, or qualified by its surface material when same-class objects
separate clearly in pixel color.
When text remains ambiguous, the engine falls back to a visual mark drawn only
in the introducing frame so overlays never leak cross-view correspondence.
Visual-prompted queries instead highlight targets with non-overlapping colored
boxes.
For continuous quantities such as depth differences, bearings, and camera
displacements, templates enforce geometric separation margins and reject
degenerate or ambiguous boundary cases so borderline geometry never yields
noisy labels.
Queries are formatted primarily as multiple-choice items with plausible
distractors and shuffled option orders alongside open-ended numeric and
bounding-box localization tasks.
Prompt wordings and option layouts vary across templates to discourage format
memorization.

\subsubsection{Verification and Quality Control}
Even when 3D geometry is exact, rendered examples can remain visually unclear
or redundant, so every candidate item must pass automated verification before
entering the training pool.
Each referenced object must meet visibility thresholds on visible area,
projected box size, truncation, and zero unknown occluders
$n_{\mathrm{unk}}(o) = 0$, together with photometric checks on the RGB image
for sufficient median luminance or clear silhouette and edge contrast on dark
materials.
Across scenes, difference hashing on unmarked base frames removes
near-duplicate examples sharing the same template and answer, while per-image
and per-source caps retain rarer templates and answers first so no single view
or layout dominates training.

Ensuring individual examples are valid still leaves room for corpus-level
statistical shortcuts, so dataset assembly applies two-stage anti-shortcut
control backed by blind text-only auditing.
First, semantic-answer balancing addresses marginal label skew within each
template $t$ containing $K_t$ semantic answers with raw counts
$\{c_a\}_{a \in \mathcal{A}_t}$.
Water-filling selects the largest per-answer cap $M_t$ keeping every answer
share within a factor $1 \le \rho_t < K_t$ of uniform:
\begin{equation}
M_t = \max\Biggl\{m \in \bigl\{1, \dots, \max_{a \in \mathcal{A}_t} c_a\bigr\} : \frac{m}{\sum_{a \in \mathcal{A}_t} \min(c_a, m)} \le \frac{\rho_t}{K_t}\Biggr\},
\label{eq:water_filling}
\end{equation}
retaining $\min(c_a, M_t)$ examples per answer while keeping option-letter
frequencies balanced.
Second, object-name debiasing removes lexical correlations between referent or
parameter words $w$ and specific answers.
For any group $(t, w)$ whose majority answer $a^*$ has $n_{t,w}$ examples
against $n'_{t,w}$ examples of other answers, the retained count
$\tilde{n}_{t,w}$ of $a^*$ is bounded against its frequency
$\hat{p}_{t,\setminus w}(a^*)$ outside the group:
\begin{equation}
\tilde{n}_{t,w} \le L_{t,w}\bigl(\tilde{n}_{t,w} + n'_{t,w}\bigr),
\qquad
L_{t,w} = \min\!\left(\frac{\rho_t}{K_t},\; \hat{p}_{t,\setminus w}(a^*) + \delta\right),
\label{eq:name_balance}
\end{equation}
capping every token's conditional answer lift at $\delta$ and dropping
single-answer shortcut tokens where $n'_{t,w} = 0$.
Because pruning in one stage alters the empirical frequencies seen by the
other, assembly alternates both stages until neither drops additional examples.
Finally, two-fold source-grouped cross-validation fits text-only rules such as
answer priors, option positions, and lexical splits, rejecting any template
whose held-out blind accuracy significantly beats chance so surviving examples
rely on visual geometry rather than textual cues.

\subsection{Dataset and Training Strategy}

\subsubsection{Dataset Composition}
Running our data engine produces a 500K open-world spatial corpus comprising
500,000 examples across 33,105 independent 3D worlds, 885,170 unique
native-resolution images, and 133 task templates.
Across the four spatial capability groups, 27.7\% of examples target 3D spatial
relations and object orientation, 27.2\% target metric perception, grounding, and
visibility, 23.2\% target multi-view integration and perspective taking, and
22.0\% target dynamic motion and action reasoning.
By input and answer format, 61.3\% of examples are single-view queries and
38.7\% span multiple views or video frames, while 95.6\% are multiple-choice
items and 4.4\% are open-ended numeric or bounding-box localization queries.

To isolate genuine world-level scaling from repeated sampling of the same
scenes, all data splits and scaling subsets are partitioned strictly by whole
3D worlds.
Held-out monitoring sets share zero worlds with the 500K training pool.
For scaling experiments from 10K to 500K examples, we construct strictly nested
subsets across 10K, 30K, 50K, 100K, and 250K without splitting any world across
scales, while matching the full corpus's capability and template proportions
within 0.25 percentage points.
Per-family statistics and subset breakdowns are detailed in
Appendix~\ref{app:dataset}.

\subsubsection{Training Strategy}
Transferring spatial competence from low-photorealism game imagery to real
photographs depends on separating geometric reasoning from visual-domain
adaptation.
To prevent stylized game textures from overwriting pre-trained visual
representations, we freeze both the vision encoder $g_{\theta_{\mathrm{vis}}}$
and multimodal projector $f_{\theta_{\mathrm{proj}}}$, updating only the
language backbone $p_{\theta_{\mathrm{llm}}}$ via one-epoch direct-answer
fine-tuning:
\begin{equation}
\min_{\theta_{\mathrm{llm}}}\;
\mathbb{E}_{(\mathbf{X}, q, y) \sim \mathcal{D}}
\Biggl[-\sum_{j=1}^{|y|} \log p_{\theta_{\mathrm{llm}}}\bigl(y_j \mid y_{<j},\, q,\, \mathbf{Z}\bigr)\Biggr],
\qquad
\mathbf{Z} = f_{\theta_{\mathrm{proj}}}\bigl(g_{\theta_{\mathrm{vis}}}(\mathbf{X})\bigr),
\label{eq:frozen_sft}
\end{equation}
where $(\mathbf{X}, q, y)$ denotes input images, query, and target answer, and
$\mathbf{Z}$ is the frozen visual token sequence.
Training images remain at native resolution to preserve fine contours and
orientation cues.

To test whether game supervision substitutes for or complements existing
corpora, we apply Eq.~\ref{eq:frozen_sft} to mixtures of game data
$\mathcal{D}_{\mathrm{game}}$ and an external real or simulated dataset
$\mathcal{D}_{\mathrm{ext}}$ under two controlled regimes.
Equal-budget replacement keeps $|\mathcal{D}| = |\mathcal{D}_{\mathrm{ext}}|$
fixed by replacing half of $\mathcal{D}_{\mathrm{ext}}$ with
$\mathcal{D}_{\mathrm{game}}$, probing one-for-one substitutability.
Additive mixing instead retains all of $\mathcal{D}_{\mathrm{ext}}$ and pools
it with $\mathcal{D}_{\mathrm{game}}$ into
$\mathcal{D} = \mathcal{D}_{\mathrm{ext}} \cup \mathcal{D}_{\mathrm{game}}$,
testing whether open-world geometry raises performance beyond either source
alone.
Both regimes use uniform random shuffling without loss reweighting or staged
curricula, isolating the complementarity of the data.

\section{Experiments}

\subsection{Experimental Setup}
\label{sec:exp_setup}

We evaluate spatial reasoning across six benchmarks spanning single- and
multi-image perception, indoor and outdoor real-world photography, perspective
taking, 3D orientation and relative depth, multi-view correspondence, and
dynamic camera or object motion: SAT-Synth and SAT-Real~\citep{ray2025sat},
MindCube~\citep{wang2025mindcube}, the six spatial subtasks of
BLINK~\citep{fu2024blink}, MMSI-Bench~\citep{yang2026mmsi}, and
3DSRBench~\citep{ma20253dsrbench}.
Following each benchmark's official protocol, we report per-benchmark accuracy
together with their six-benchmark unweighted average (Avg.).
For each fine-tuning configuration, we report the mean accuracy over multiple 
independent training runs with different random seeds.
We train our game-supervised models on four backbones across two model
generations: Qwen2.5-VL-3B/7B-Instruct~\citep{bai2025qwen25vl} and
Qwen3-VL-4B/8B-Instruct~\citep{qwen2025qwen3vl}.
Under the identical evaluation pipeline, we compare against larger untuned
general VLMs including Qwen2.5-VL-32B/72B~\citep{bai2025qwen25vl},
Qwen3-VL-32B~\citep{qwen2025qwen3vl}, Qwen3.5-9B/35B-A3B~\citep{qwen2026qwen35},
and InternVL3.5-8B/38B~\citep{wang2025internvl35}, as well as spatial
specialist VLMs including ViLaSR-7B~\citep{wu2025vilasr},
VST-7B-SFT/RL~\citep{yang2025vst}, and
SenseNova-SI-1.1/1.3-Qwen3-8B~\citep{cai2026sensenovasi}.
For real-data augmentation and simulator-complementarity studies, we pair our
game data with the official distribution-aligned MindCube training
split~\citep{wang2025mindcube} and SAT indoor-simulator training
data~\citep{ray2025sat,deitke2022procthor}.
Full training hyperparameters, benchmark split sizes, official metrics,
deterministic greedy decoding settings, and judge details are provided in
Appendix~\ref{app:train_eval}.

\subsection{Main Results}
\label{sec:exp_main}

\begin{table*}[t]
\centering
\caption{Main results across six spatial reasoning benchmarks. Models are grouped into general open-source VLMs, spatial-reasoning specialist VLMs, and our base vs.\ game-supervised models trained solely on 500K open-world Game examples. \textbf{Bold} and \underline{underline} denote the best and second-best scores per column.}
\label{tab:main_results}
\resizebox{\textwidth}{!}{%
\begin{tabular}{lccccccc}
\toprule
Model & SAT-Synth$\uparrow$ & SAT-Real$\uparrow$ & MindCube$\uparrow$ & BLINK$\uparrow$ & MMSI$\uparrow$ & 3DSR$\uparrow$ & Avg.$\uparrow$ \\
\midrule
\multicolumn{8}{l}{\textit{General Open-Source VLMs}} \\
Qwen2.5-VL-32B-Instruct & 61.5 & 69.3 & 39.4 & 66.6 & 28.5 & 49.8 & 52.5 \\
Qwen2.5-VL-72B-Instruct & 63.5 & 67.3 & 44.2 & 69.0 & 32.2 & 54.1 & 55.1 \\
Qwen3-VL-32B-Instruct & 73.7 & 76.3 & 34.4 & 70.9 & 33.4 & 56.9 & 57.6 \\
Qwen3.5-9B & 70.1 & 76.0 & 40.9 & 74.1 & 32.6 & 47.5 & 56.8 \\
Qwen3.5-35B-A3B & 73.2 & 77.3 & 46.9 & 73.0 & 33.5 & 47.9 & 58.6 \\
InternVL3.5-8B & 53.1 & 56.7 & 37.6 & 68.4 & 28.7 & 50.1 & 49.1 \\
InternVL3.5-38B & 61.2 & 62.0 & 46.2 & 69.4 & 29.1 & 52.6 & 53.4 \\
\midrule
\multicolumn{8}{l}{\textit{Spatial Specialist VLMs}} \\
ViLaSR-7B & 64.6 & 65.3 & 33.4 & 55.4 & 29.4 & 45.7 & 49.0 \\
VST-7B-SFT & 65.0 & 65.0 & 37.3 & 75.5 & 32.2 & 52.9 & 54.7 \\
VST-7B-RL & 59.2 & 56.7 & 38.1 & \textbf{78.8} & 33.0 & 55.7 & 53.6 \\
SenseNova-SI-1.1-Qwen3-8B & 63.8 & 72.7 & \textbf{73.5} & 64.2 & \underline{36.4} & 52.1 & 60.4 \\
SenseNova-SI-1.3-Qwen3-8B & 65.6 & 76.7 & \underline{68.3} & 67.2 & \textbf{39.0} & 55.7 & 62.1 \\
\midrule
\multicolumn{8}{l}{\textit{Ours (Pure Game Supervision)}} \\
Qwen2.5-VL-7B-Instruct & 61.1 & 58.0 & 33.0 & 66.2 & 28.2 & 46.8 & 48.9 \\
\rowcolor{green!10}
Qwen2.5-VL-7B + Game-500K & \textbf{86.9} & \underline{79.3} & 51.3 & 77.6 & 34.1 & \underline{57.2} & \underline{64.4} \\
\cmidrule(lr){1-8}
Qwen3-VL-8B-Instruct & 60.5 & 70.3 & 30.2 & 70.1 & 31.0 & 53.6 & 52.6 \\
\rowcolor{green!10}
Qwen3-VL-8B + Game-500K & \underline{85.7} & \textbf{80.7} & 52.0 & \underline{78.6} & 35.2 & \textbf{60.3} & \textbf{65.4} \\
\bottomrule
\end{tabular}%
}
\end{table*}

In Table~\ref{tab:main_results}, supervising VLMs solely with 500K open-world
Game examples lifts Qwen2.5-VL-7B-Instruct by $15.5$ pp from $48.9\%$ to $64.4\%$
and Qwen3-VL-8B-Instruct by $12.8$ pp from $52.6\%$ to $65.4\%$.
Both backbones improve across all six benchmarks without regression, confirming
transferable 3D geometric competence rather than adaptation to a specific
architecture or format.
Under the same protocol, much larger untuned open-source models up to 72B,
including Qwen2.5-VL-72B-Instruct at $55.1\%$ and Qwen3.5-35B-A3B at $58.6\%$,
remain well below our fine-tuned 7B and 8B models, showing that targeted 3D
geometric supervision addresses spatial deficits that general pre-training and
parameter scaling alone rarely close.

\begin{figure*}[t]
\centering
\includegraphics[width=\textwidth]{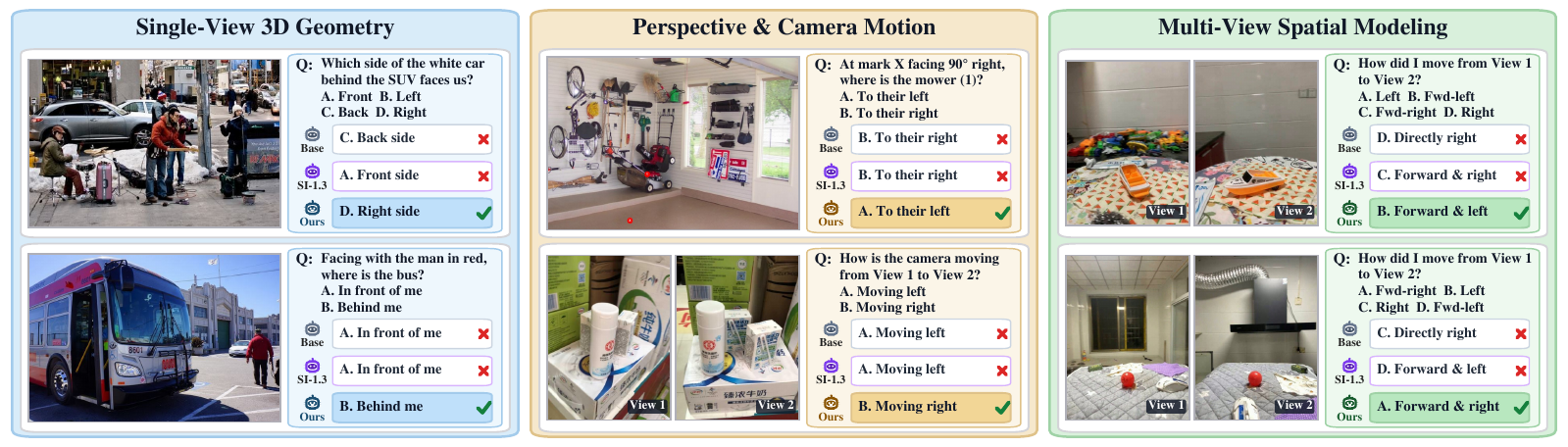}
\caption{Qualitative real-world comparisons on Qwen3-VL-8B-Instruct across single-view 3D geometry, perspective and camera motion, and multi-view spatial modeling. Across challenging indoor and outdoor single- and multi-view queries, our pure game-supervised model (Ours, Game-500K) answers accurately where both the untuned base (Base) and the spatial specialist SenseNova-SI-1.3-Qwen3-8B (SI-1.3) fail.}
\label{fig:case_study}
\end{figure*}

The largest gains appear on dynamic perspective taking and action reasoning in
SAT-Synth and SAT-Real, multi-view mental modeling in MindCube, and 3D object
orientation in 3DSRBench, where both backbones gain $7$ to $26$ pp.
These tasks all require reasoning over viewpoint transformations, relative
camera motion, and 3D object frames rather than static 2D appearance.
Such supervision is expensive and noisy to reconstruct from real photographs,
whereas a 3D open-world game engine exposes exact camera poses, object
orientations, and occlusion geometry directly.
By programmatically placing cameras, varying viewpoints, and composing diverse
indoor and outdoor scenes, the game environment supplies clean geometric
supervision precisely where standard vision--language pre-training is weakest.
Figure~\ref{fig:case_study} illustrates representative real-world examples
across single-view 3D geometry, perspective and camera motion, and multi-view
spatial modeling where our game-supervised model succeeds while both the untuned
base and SenseNova-SI-1.3 fail.

Against spatial specialist VLMs built on matched backbones, pure game
supervision achieves competitive or higher overall averages despite relying on a
single synthetic data source.
On Qwen2.5-VL-7B, Game-500K reaches $64.4\%$, ahead of ViLaSR-7B at $49.0\%$,
VST-7B-RL at $53.6\%$, and VST-7B-SFT at $54.7\%$; on Qwen3-VL-8B, Game-500K
reaches $65.4\%$, above SenseNova-SI-1.1-Qwen3-8B at $60.4\%$ and
SenseNova-SI-1.3-Qwen3-8B at $62.1\%$.
At the same time, individual benchmarks reflect distinct data-source strengths
rather than a strict dominance order: SenseNova-SI draws on multi-million
real-world and indoor 3D corpora and leads clearly on MindCube and MMSI, while
VST-7B-RL slightly leads on BLINK.
Overall, pure game supervision stands out for delivering regression-free gains
across all six benchmarks, demonstrating its effectiveness as a general spatial 
training source alongside existing real-world corpora.

\subsection{Data Scaling Behavior}
\label{sec:exp_scaling}

\begin{figure*}[t]
\centering
\includegraphics[width=\textwidth]{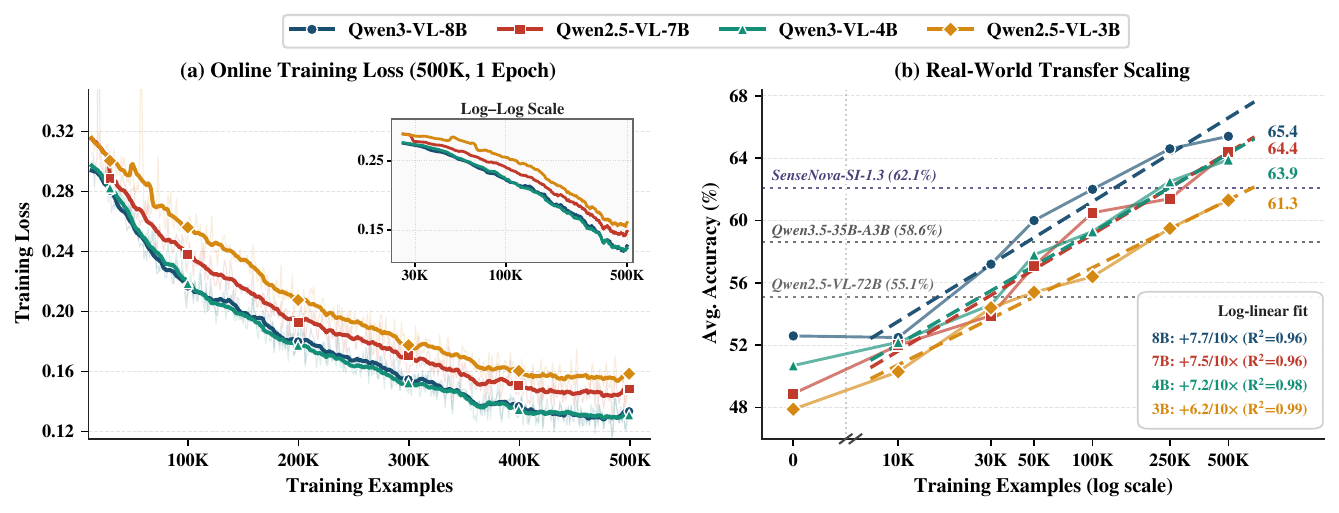}
\caption{Data scaling behavior of open-world game supervision across four VLM backbones spanning two generations. \textbf{(a)} Smoothed 1-epoch online training loss over 500K unique game examples. \textbf{(b)} Six-benchmark overall spatial accuracy on a logarithmic scale, showing empirical trajectories (solid), log-linear fits (dashed).}
\label{fig:data_scaling}
\end{figure*}

We study how spatial transfer scales with open-world game data across four
backbones spanning two generations (Qwen2.5-VL-3B/7B and Qwen3-VL-4B/8B),
trained on nested subsets from $10\text{K}$ to $500\text{K}$ examples.
In Figure~\ref{fig:data_scaling}(a), 1-epoch online training loss decreases
smoothly and steadily throughout all $500\text{K}$ examples for every
backbone, following a clean power-law decay in log--log coordinates.
In Figure~\ref{fig:data_scaling}(b), overall spatial accuracy grows
log-linearly from $10\text{K}$ to $500\text{K}$ ($R^2 = 0.96\text{--}0.99$),
lifting Qwen2.5-VL-3B to $61.3\%$, Qwen3-VL-4B to $63.9\%$, Qwen2.5-VL-7B to
$64.4\%$, and Qwen3-VL-8B to $65.4\%$.
All four models surpass untuned Qwen2.5-VL-72B ($55.1\%$) by $50\text{K}$
examples and Qwen3.5-35B-A3B ($58.6\%$) by $250\text{K}$, while the 4B, 7B, and
8B models exceed the spatial specialist SenseNova-SI-1.3 ($62.1\%$) by
$250\text{K}$--$500\text{K}$.

These scaling trajectories confirm that open-world game supervision not only
transfers directly to real-world benchmarks, but scales predictably with data
volume and model capacity.
Log-linear scaling slopes rise monotonically with parameter count, from
$+6.2$ pp per $10\times$ data on 3B to $+7.2$ pp on 4B, $+7.5$ pp on 7B, and
$+7.7$ pp on 8B, showing that larger models extract stronger real-world
transfer from each decade of game supervision.
Moreover, although Qwen3-VL-8B and Qwen3-VL-4B follow nearly identical online
loss curves on game data, the 8B model converts the same in-domain fit into
consistently higher overall spatial accuracy.
Together, these results show that scaling open-world game data reliably drives
real-world spatial generalization across architectures and sizes, with stronger
backbones translating additional game supervision into larger downstream gains.

\subsection{Augmenting Real-World Spatial Data}
\label{sec:exp_mindcube}

\begin{table}[t]
\centering
\caption{Real-world spatial data augmentation on MindCube using Qwen3-VL-8B-Instruct (accuracy, \%). ``Real'' denotes real-world photographs from MindCube; ``Game'' denotes open-world game data.}
\label{tab:real_mindcube}
\footnotesize
\setlength{\tabcolsep}{4.5pt}
\begin{tabular}{lcccc}
\toprule
Training Data & Among$\uparrow$ & Around$\uparrow$ & Rotation$\uparrow$ & Overall$\uparrow$ \\
\midrule
Untuned Base & 29.5 & 29.6 & 33.0 & 30.2 \\
\midrule
Game-10K & 34.7 & 66.1 & 31.7 & 41.6 \\
Game-100K & 47.9 & 53.9 & 36.2 & 47.1 \\
Real-10K & 83.3 & 75.6 & \underline{66.5} & 78.3 \\
\midrule
Real-5K + Game-5K & 77.7 & 76.4 & 64.0 & 74.8 \\
Real-10K + Game-10K & \underline{85.1} & \underline{79.2} & \textbf{67.0} & \underline{80.3} \\
Real-10K + Game-100K & \textbf{90.8} & \textbf{89.6} & 61.5 & \textbf{85.0} \\
\bottomrule
\end{tabular}
\end{table}

We test whether open-world game data augments real-world spatial training data
on Qwen3-VL-8B-Instruct, using $10\text{K}$ official, distribution-aligned
MindCube training examples and evaluating on MindCube.
In Table~\ref{tab:real_mindcube}, game supervision alone raises overall accuracy
from $30.2\%$ to $41.6\%$ at $10\text{K}$ and $47.1\%$ at $100\text{K}$, whereas
in-domain Real-10K reaches $78.3\%$.
Under a fixed $10\text{K}$ budget, replacing half of the real photographs with
game data lowers overall accuracy to $74.8\%$.
In contrast, retaining the full real pool yields monotonic gains: adding
$10\text{K}$ game examples raises overall accuracy by $2.0$ pp to $80.3\%$, and
adding $100\text{K}$ pushes it another $4.7$ pp to $85.0\%$, lifting Among to
$90.8\%$ and Around to $89.6\%$.

These comparisons clarify how game supervision augments scarce real-world data:
open-world game data does not substitute for unsaturated in-domain photographs
one-for-one, but acts as a scalable geometric multiplier once the real split is
preserved.
Because the $10\text{K}$ real pool is small and unevenly distributed, halving it
leaves insufficient in-domain coverage of real layouts and camera patterns,
explaining the drop under equal-budget replacement.
Once all real photographs are retained, pairing them with Game-10K supplies
broader cross-view correspondence while preserving in-domain grounding, and
scaling further to Game-100K fills geometric sparsity across multi-camera
viewpoints, yielding the steepest gains on layout-intensive Among and Around
queries.
Preserving scarce real photographs while scaling open-world game data therefore
consistently strengthens multi-view spatial reasoning and raises the in-domain
performance ceiling well beyond pure real-world training.

\subsection{Complementing Indoor Simulators}
\label{sec:exp_sat}

\begin{table*}[t]
\centering
\caption{Complementarity with procedural indoor-simulator supervision on SAT using Qwen3-VL-8B-Instruct (accuracy, \%), following the official SAT reporting format with SAT-Real overall accuracy and SAT-Synth per-category breakdown. ``Game'' denotes open-world game data and ``SAT'' denotes indoor-simulator training data.}
\label{tab:sat_complementarity}
\footnotesize
\setlength{\tabcolsep}{6pt}
\begin{tabular}{lccccccc}
\toprule
 & SAT-Real & \multicolumn{6}{c}{SAT-Synth} \\
\cmidrule(lr){2-2}\cmidrule(lr){3-8}
Training Data & Overall$\uparrow$ & EgoM$\uparrow$ & ObjM$\uparrow$ & EgoAct$\uparrow$ & GoalAim$\uparrow$ & Pers$\uparrow$ & Overall$\uparrow$ \\
\midrule
Untuned Base & 70.3 & 88.5 & 63.1 & 58.0 & 78.4 & 26.0 & 60.5 \\
\midrule
Game-166K & 75.3 & 94.6 & 69.2 & 86.5 & 97.5 & 92.8 & 87.9 \\
SAT-166K & 67.3 & \textbf{100.0} & \underline{94.8} & \textbf{96.4} & \textbf{99.4} & 99.6 & \textbf{97.8} \\
\midrule
SAT-83K + Game-83K & \underline{78.3} & \textbf{100.0} & 93.6 & 95.4 & \underline{98.7} & \textbf{100.0} & \underline{97.2} \\
SAT-166K + Game-166K & \textbf{83.7} & \underline{99.8} & \textbf{95.4} & \underline{96.2} & \textbf{99.4} & \underline{99.7} & \textbf{97.8} \\
\bottomrule
\end{tabular}
\end{table*}

We test whether open-world game data complements procedural indoor-simulator
supervision on Qwen3-VL-8B-Instruct, comparing single-source training against
equal-budget and full mixtures on SAT.
In Table~\ref{tab:sat_complementarity}, SAT-166K saturates SAT-Synth at $97.8\%$,
yet drops $3.0$ pp below the untuned base on SAT-Real to $67.3\%$; conversely,
Game-166K lifts SAT-Synth to $87.9\%$ and raises SAT-Real to $75.3\%$, beating
SAT-166K by $8.0$ pp on its own real split.
Under a matched budget, SAT-83K + Game-83K retains $97.2\%$ on SAT-Synth while
raising SAT-Real to $78.3\%$, surpassing SAT-166K by $11.0$ pp and Game-166K by
$3.0$ pp.
Combining both pools in full pushes SAT-Real further to $83.7\%$, $16.3$ pp
above SAT-166K and $8.3$ pp above Game-166K, while matching the $97.8\%$
SAT-Synth ceiling.

These comparisons highlight a clear structural complementarity between indoor
simulators and an open-world game.
Procedural indoor simulators excel at fine-grained, controllable room-scale
dynamics, allowing SAT-166K to approach the ceiling on SAT-Synth, yet their
confined indoor layouts, repetitive object assets, and uniform synthetic
rendering restrict visual and geometric diversity and hinder transfer to
real-world scenes on SAT-Real.
The open-world game environment provides far broader indoor--outdoor geometry,
varied illumination, and unconstrained multi-camera viewpoints, enabling
stronger real-world transfer on SAT-Real.
Combining the two environments pairs controllable indoor dynamic interactions
with open-world visual and geometric diversity, allowing even an equal-budget
mixture to preserve synthetic accuracy while surpassing both single sources on
real photographs, and full joint training amplifies this synergy further.

\subsection{Ablation Studies}
\label{sec:exp_ablation}

We ablate anti-shortcut quality control, visual module freezing, and training
image resolution on Qwen3-VL-8B-Instruct at 100K scale under the protocol of
Section~\ref{sec:exp_setup} and Appendix~\ref{app:train_eval}.

\begin{table}[t]
\centering
\caption{Controlled ablations on Qwen3-VL-8B-Instruct (100K Game examples). \textbf{Default} applies two-stage anti-shortcut quality control, freezes both the vision encoder and multimodal projector, and trains at native $1\times$ pixel area ($640\times 360$). $\Delta$ denotes Avg.\ change relative to Default.}
\label{tab:ablations}
\resizebox{\textwidth}{!}{%
\begin{tabular}{lcccccccc}
\toprule
Ablation Setting & SAT-Synth$\uparrow$ & SAT-Real$\uparrow$ & MindCube$\uparrow$ & BLINK$\uparrow$ & MMSI$\uparrow$ & 3DSR$\uparrow$ & Avg.$\uparrow$ & $\Delta$ \\
\midrule
\textbf{Default (Full QC, Frozen, $1\times$)} & \underline{84.7} & 79.0 & 47.1 & \textbf{71.8} & 32.7 & \underline{56.8} & \textbf{62.0} & --- \\
\midrule
\multicolumn{9}{l}{\textit{(a) Anti-Shortcut Quality Control}} \\
\quad w/o Object-Name Debiasing & 84.0 & \underline{79.3} & 46.0 & 66.5 & 31.6 & \textbf{58.3} & 61.0 & $-1.0$ \\
\quad w/o Both Stages (Raw Unbalanced) & 80.5 & \textbf{80.0} & 40.5 & 67.2 & \textbf{33.5} & \underline{56.8} & 59.7 & $-2.3$ \\
\midrule
\multicolumn{9}{l}{\textit{(b) Visual Module Freezing}} \\
\quad Vision Frozen, Projector Trainable & 83.8 & \textbf{80.0} & \underline{47.3} & \underline{68.4} & \underline{33.2} & 54.1 & \underline{61.1} & $-0.9$ \\
\quad Vision Trainable, Projector Trainable & 65.3 & 67.7 & 42.0 & 59.9 & 29.9 & 40.3 & 50.8 & $-11.2$ \\
\midrule
\multicolumn{9}{l}{\textit{(c) Training Image Resolution}} \\
\quad $1/4\times$ Pixels ($320\times 180$) & \textbf{86.8} & 78.6 & \textbf{49.7} & 64.2 & 31.5 & 54.9 & 60.9 & $-1.1$ \\
\quad $1/16\times$ Pixels ($160\times 90$) & 79.3 & 75.9 & 43.3 & 62.3 & 31.3 & 54.1 & 57.7 & $-4.3$ \\
\bottomrule
\end{tabular}%
}
\end{table}

\paragraph{Anti-shortcut quality control.}
Disabling object-name debiasing alone lowers Avg.\ by $1.0$ pp, hurting BLINK
and MMSI most sharply as lexical correlations between object names and spatial
answers distract the model from visual evidence.
Further removing semantic-answer balancing drops Avg.\ another $1.3$ pp to
$59.7\%$, with the steepest losses shifting to MindCube and SAT-Synth as
marginal answer skew weakens multi-view and compositional reasoning.
Because the two stages suppress distinct text-level shortcuts across different
benchmarks, combining both is essential to compel genuine 3D geometric learning.

\paragraph{Visual module freezing.}
Freezing both the vision encoder and projector achieves $62.0\%$ Avg., $9.4$ pp
above the untuned base, whereas training both triggers severe visual-domain
drift and collapses Avg.\ below the untuned base to $50.8\%$, with the heaviest
losses on 3DSRBench, BLINK, and SAT-Real.
Stylized game textures overwrite pre-trained visual representations and degrade
basic real-image depth and proximity cues.
Even unfreezing only the projector lowers Avg.\ by $0.9$ pp and weakens BLINK
and 3DSRBench as the adapter overfits game visual statistics.
Keeping the visual front end frozen therefore preserves pre-trained real-world
perception and confines adaptation to 3D geometric reasoning in the language
backbone.

\paragraph{Training image resolution.}
Downsampling training images from $1\times$ to $1/4\times$ and $1/16\times$
while evaluating at native resolution lowers Avg.\ monotonically, yet even
$1/16\times$ still beats the untuned base by $5.1$ pp, confirming that transfer
operates primarily through coarse 3D scene layout, occlusion structure, and
multi-view geometry rather than photorealistic texture.
Because Qwen3-VL maps $1/4\times$ and $1/16\times$ inputs to the same
visual-token budget, the extra $3.2$ pp drop rules out token-count shrinkage
and isolates genuine spatial-detail loss once object contours and facing cues
blur.
At $1/4\times$, SAT-Synth and MindCube rise slightly because coarse layout and
ego-motion queries tolerate mild smoothing of blocky textures, whereas
fine-grained correspondence, object front-facing orientation, and small-object
motion degrade on BLINK and 3DSRBench.
Native $1\times$ resolution therefore strikes the best balance across coarse and
fine-grained spatial reasoning.

\section{Conclusion}

We present Game as Environment, turning a 3D open-world game into a
lightweight, CPU-only spatial data engine that generates balanced, verified VQA
with deterministic geometry and procedurally expandable indoor--outdoor worlds
without costly real capture or heavy rendering.
Models trained solely on game data improve across six spatial benchmarks
without regression, surpass matched specialists and untuned VLMs up to 72B on
average, and scale log-linearly with steeper slopes at higher capacity.
This shows that exact, diverse 3D geometry rather than photorealistic rendering
is the main driver of spatial scaling, closing geometric gaps in viewpoint,
multi-view, and 3D orientation reasoning that pre-training and parameter scale
alone leave open.
Controlled ablations confirm that transfer draws mainly on scene layout,
occlusion, and multi-view geometry rather than surface texture, provided that
frozen visual modules avoid domain drift and anti-shortcut filtering removes
text cues.
In joint training, open-world game data plays complementary roles across data
sources, serving as a geometric multiplier once scarce real photographs are
retained and supplying the scene diversity needed to overcome overfitting in
indoor simulators and strengthen real-world transfer.
Together, these findings establish Game as Environment as a low-cost, scalable,
and verifiable paradigm for advancing real-world spatial reasoning in
multimodal foundation models.

\bibliographystyle{iclr2027_conference}
\bibliography{reference}

\beginappendix

\section{Data Engine Design and Implementation Details}
\label{app:engine}

\subsection{Scene Topology, Physical Placement, and Viewpoint Planning}
\label{app:world_construction}

\paragraph{Terrain grounding and room--portal topology.}
For each newly seeded world, the site selector reads the live voxel volume,
extracts the topmost solid ground surface excluding canopies and thin foliage,
and fits a least-squares plane to estimate local slope and roughness across
varied terrain morphologies.
On multi-layer terrain containing overhangs or caves, a connected-surface pass
traces the contiguous walkable support layer from the site origin so built
structures rest on continuous terrain rather than over subterranean cavities.
For partitioned indoor and cross-space layouts, the topology builder
temporarily seals bounded doorway gaps between interior wall segments so floor
cells split into 4-connected room components with compact axis-aligned
rectangle covers.
Every unsealed doorway touching two or more rooms is then recorded as an
explicit portal linking those rooms.

\paragraph{Parametric object catalog and physical placement.}
Task objects draw from a diverse catalog of parametric 3D voxel assemblies
combining grammar primitives, structural modifiers, composite structures, and
multi-part furniture built from additive boxes and subtractive cutouts,
alongside native unit-cube objects with fixed geometry and surface textures.
Relational placement enforces exact voxel-level physical constraints: every
bottom voxel of a supported object must rest on a solid cell of its support,
contained and partially contained objects are verified against the support's
interior cavity, and contact pairs verify zero-gap face adjacency.

\paragraph{Visibility-guided viewpoints and verified dynamics.}
Static and occlusion cameras are chosen via a coarse low-resolution 3D DDA
pre-pass over collision-free candidate poses rather than random sampling.
Static views rank candidates by unoccluded full-shape coverage, joint object
visibility, and orientation alignment, adding a widely separated second azimuth
for non-box shapes so recessed features remain visible.
Occlusion views instead select poses whose coarse hidden fraction best matches
requested occlusion levels from unoccluded to fully hidden before capturing at
native resolution.
Dynamic camera trajectories covering translations, rotations, stationary
controls, and multi-waypoint routes are validated against post-execution pose
readback to reject collisions or off-axis drift.
Voxel-level object motion edits select only non-load-bearing instances, verify
solid ground beneath the destination footprint, pre-check visibility from
static and shifted cameras alongside stationary controls, and confirm final
placement via live voxel readback.

\subsection{Camera Geometry, Front-Face Legibility, and Motion Criteria}
\label{app:camera_dda}

\paragraph{Camera basis and exact ray--projection duality.}
All frames are rendered at $W \times H = 640 \times 360$ with vertical field of
view $\alpha = 70^\circ$ and camera eye height $1.62$ blocks above foot
elevation.
Given camera yaw $\phi$ and pitch $\theta$, the orthonormal camera basis
$(\mathbf{r}, \mathbf{u}, \mathbf{f})$ used in Eq.~\ref{eq:camera_ray} is
\begin{equation}
\mathbf{f} = \bigl(-\sin\phi\cos\theta,\; -\sin\theta,\; \cos\phi\cos\theta\bigr),
\qquad
\mathbf{r} = \bigl(-\cos\phi,\; 0,\; -\sin\phi\bigr),
\qquad
\mathbf{u} = \mathbf{r} \times \mathbf{f}.
\label{eq:app_camera_basis}
\end{equation}
Since $\mathbf{r} \cdot \mathbf{f} = 0$ and $\|\mathbf{r}\| = \|\mathbf{u}\|
= \|\mathbf{f}\| = 1$, every ray $\mathbf{d}(x, y)$ satisfies
$\mathbf{d}(x, y) \cdot \mathbf{f} = 1$, so the first-hit ray parameter equals
axial depth along $\mathbf{f}$.
Projecting any 3D point $\mathbf{e} + t\,\mathbf{d}(x, y)$ at positive depth
$t > 0$ back onto the image plane recovers the exact pixel index
$(x - \tfrac{1}{2}, y - \tfrac{1}{2})$ without half-pixel offset.
Before stepping along the smallest boundary crossing parameter in $\mathcal{G}$,
each ray is clipped to the queried volume via axis-aligned slab intersection,
and non-cube blocks, translucent geometry, and multi-axis voxel edge or corner
ties are conservatively labeled $c_{\mathrm{unk}}$.

\paragraph{Viewpoint-dependent front-face legibility.}
An intrinsic horizontal unit front vector $\hat{\mathbf{n}}_o$ does not by
itself guarantee that every camera viewpoint can visually distinguish an
object's front from its rear.
Let $\mathbf{c}_o$ be the 3D center of object $o$, let $\Pi_{xz}$ denote
horizontal projection onto the ground plane, and for
$\|\Pi_{xz}(\mathbf{e} - \mathbf{c}_o)\| > 0$ define the unit horizontal eye
direction $\hat{\mathbf{h}}_o = \Pi_{xz}(\mathbf{e} - \mathbf{c}_o) /
\|\Pi_{xz}(\mathbf{e} - \mathbf{c}_o)\|$.
By projecting the object's voxels onto its front--height plane, the engine
checks whether its side silhouette is invariant under front--back reflection
along $\hat{\mathbf{n}}_o$.
Multi-voxel objects with a front--back symmetric side silhouette require the
camera to lie within a front viewing cone of half-angle $\psi_{\max}$ so the
front cannot be mistaken for the rear, whereas single textured unit-cube blocks
with front-face center
$\mathbf{p}_o = \mathbf{c}_o + \tfrac{1}{2}\hat{\mathbf{n}}_o$ and face-to-eye
vector $\mathbf{w}_o = \mathbf{e} - \mathbf{p}_o$ must additionally meet a
minimum projected front-face pixel area $A_{\min}$:
\begin{equation}
\hat{\mathbf{h}}_o \cdot \hat{\mathbf{n}}_o \ge \cos\psi_{\max},
\qquad
A_{\mathrm{front}}(o) = f_{\ell}^2\,\frac{\mathbf{w}_o \cdot \hat{\mathbf{n}}_o}{\|\mathbf{w}_o\|^3} \ge A_{\min}.
\label{eq:app_front_legibility}
\end{equation}
Because radial distance $\|\mathbf{w}_o\|$ is at least axial depth along
$\mathbf{f}$, $A_{\mathrm{front}}(o)$ provides a conservative solid-angle lower
bound on the unit front face's perspective pixel area, keeping orientation
labels visually readable.

\paragraph{Sign-invariance criterion for counterfactual forward motion.}
For unobstructed forward paths, counterfactual queries asking whether walking
along a horizontal unit heading $\hat{\mathbf{m}}$ moves the observer closer to
or farther from object $o$ without stating a fixed step length are well-posed
only if the distance change
$g_o(t) = \|\mathbf{c}_o - (\mathbf{e} + t\,\hat{\mathbf{m}})\| -
\|\mathbf{c}_o - \mathbf{e}\|$ keeps a fixed sign over the template's entire
posed step range $t \in (0, T_{\max}]$.
Expanding $\|\mathbf{c}_o - \mathbf{e} - t\,\hat{\mathbf{m}}\|^2 -
\|\mathbf{c}_o - \mathbf{e}\|^2 = t\bigl(t - 2(\mathbf{c}_o -
\mathbf{e})\cdot\hat{\mathbf{m}}\bigr)$ for unit vector $\hat{\mathbf{m}}$
gives the exact sign-invariance condition:
\begin{equation}
\operatorname{sgn}\bigl(g_o(t)\bigr) =
\begin{cases}
+1 & \text{if } (\mathbf{c}_o - \mathbf{e})\cdot\hat{\mathbf{m}} \le 0, \\
-1 & \text{if } T_{\max} < 2\,(\mathbf{c}_o - \mathbf{e})\cdot\hat{\mathbf{m}},
\end{cases}
\qquad \forall\, t \in (0, T_{\max}].
\label{eq:app_forward_motion}
\end{equation}
Whenever $0 < 2\,(\mathbf{c}_o - \mathbf{e})\cdot\hat{\mathbf{m}} \le
T_{\max}$, walking forward approaches and then passes $\mathbf{c}_o$, reversing
or zeroing $g_o(t)$ inside $(0, T_{\max}]$, so such configurations are
automatically rejected alongside cases whose endpoint distance change falls
below the geometric separation margin.

\subsection{Referent Guards, Blind Shortcut Auditing, and CPU Throughput}
\label{app:disambiguation_qc}

\paragraph{Referent conflict rules and photometric legibility.}
Textual referent resolution excludes object classes easily confused with built
architecture such as walls, columns, staircases, and doorways, and blocks
native block names whenever the same material occurs in surrounding structures
or terrain.
It also rejects lexical shadowing whenever a block name appears as the material
of another task object or as a whole word inside a compound material name in
the scene.
Material qualifiers require clear separation in mean RGB color over each
object's exact visible mask, while fallback visual marks use digits for
multiple-choice items and letters for open numeric items so mark tokens never
collide with answer labels.
Calibrated block- and sky-light propagation together with luminance and
boundary-contrast checks confirm that every referenced target stays visually
legible against its local background before acceptance.

\paragraph{Scene-clustered blind shortcut auditing.}
After alternating Water-Filling and Name-Balance assembly from
Eqs.~\ref{eq:water_filling} and~\ref{eq:name_balance}, every template undergoes
two-fold image-free cross-validation with folds deterministically hashed by
scene source group $s \in \{1, \dots, S\}$ so scenes never leak across folds.
For multiple-choice templates, image-free rules fitted on one fold and scored
on the other cover answer priors, option-position priors, single-token splits
over stems and referent names, stem mention order, option length, and numeric
option rank, breaking ties by example hash to avoid position bias.
Because multiple questions from the same scene are positively correlated, let
$\bar{y}_s \in [0, 1]$ be the held-out blind accuracy averaged over questions
in scene source $s$ and $\bar{p}_S = \frac{1}{S}\sum_{s=1}^S \bar{y}_s$.
Treating each scene source as one independent cluster yields a conservative
Wilson score lower bound with normal critical value $z > 0$ at effective sample
size $S$:
\begin{equation}
p_{\mathrm{low}}(S) =
\frac{\bar{p}_S + \frac{z^2}{2S} - z\sqrt{\frac{\bar{p}_S(1 - \bar{p}_S)}{S} + \frac{z^2}{4S^2}}}
{1 + \frac{z^2}{S}}.
\label{eq:app_wilson_audit}
\end{equation}
Since $\bar{y}_s \in [0, 1]$ implies $\bar{y}_s^2 \le \bar{y}_s$, the variance
of each cluster mean is bounded above by $\mu(1 - \mu)$ for
$\mu = \mathbb{E}[\bar{y}_s]$, so evaluating the Wilson bound at cluster count
$S$ rather than raw question count prevents within-scene correlation from
inflating significance.
A template is flagged whenever its overall held-out blind accuracy
$\hat{p}_{\mathrm{blind}}$ exceeds random-chance accuracy $p_{\mathrm{chance}}$
by at least a margin $\Delta_{\mathrm{flag}} > 0$ while
$p_{\mathrm{low}}(S) > p_{\mathrm{chance}}$.
Open numeric templates are audited analogously under Mean Relative Accuracy
against constant train-median predictions and single-word median splits.
In the resulting 500K corpus, surviving binary multiple-choice items contain
$143{,}754$ A answers at $50.07\%$ and $143{,}336$ B answers at $49.93\%$, while
four-option items preserve near-uniform option balance across A through D.

\paragraph{CPU-only generation throughput.}
Because world construction, software rasterization, voxel readback, exact 3D
DDA visibility extraction, and automated verification execute purely on CPUs
without GPUs, data production scales horizontally across standard multi-core
servers without contending for training accelerators.
Across $32$ to $36$ concurrent CPU workers, the engine sustains $390$ to $430$
verified 3D worlds per hour at roughly $23$\,MB of net storage per verified
scene.

\section{Task Taxonomy, Dataset Statistics, and Representative Examples}
\label{app:dataset}

\subsection{Task Family Taxonomy}
\label{app:taxonomy}

Table~\ref{tab:app_taxonomy} organizes the 500K open-world spatial corpus into
13 task families across the four capability groups from
Section~\ref{sec:vqa_synthesis}, covering 133 unique templates in total.
By input modality, $306{,}734$ examples use single-view inputs and
$193{,}266$ span multiple views or sequential frames.
Among the $477{,}787$ multiple-choice items, $287{,}090$ have two options,
$171{,}130$ have four options, and $19{,}567$ have three, five, or six options.
The remaining $22{,}213$ open-ended items consist of $16{,}500$ visible 2D
bounding-box localization queries and $5{,}713$ numeric multi-frame counting
queries.

\begin{table*}[t]
\centering
\caption{Taxonomy of the 500K open-world spatial corpus across four spatial capability groups and 13 task families.}
\label{tab:app_taxonomy}
\scriptsize
\setlength{\tabcolsep}{3.5pt}
\begin{tabular}{cccccc}
\toprule
Capability Group & Task Family & Core Spatial Scope & Views & Format & Examples \\
\midrule
\multirow{3}{*}{\begin{tabular}{@{}c@{}}3D Relations \&\\Orientation (27.7\%)\end{tabular}}
 & 3D Spatial Relations & \begin{tabular}{@{}c@{}}Left/right/front/back, above/below,\\support, contact, and containment\end{tabular} & Single / Multi & MCQ & 93,604 \\[4pt]
 & Intrinsic Orientation & \begin{tabular}{@{}c@{}}Object facing, camera-facing side,\\and parallel or aligned headings\end{tabular} & Single / Multi & MCQ & 45,087 \\
\midrule
\multirow{9}{*}{\begin{tabular}{@{}c@{}}Metric Perception,\\Grounding \&\\Visibility (27.2\%)\end{tabular}}
 & Relative Depth \& Distance & \begin{tabular}{@{}c@{}}Camera-to-surface depth and\\pairwise 3D object distance\end{tabular} & Single / Multi & MCQ & 34,919 \\[4pt]
 & Physical Size \& Elevation & \begin{tabular}{@{}c@{}}Object physical height, world\\elevation, and width--length ratios\end{tabular} & Single / Multi & MCQ & 27,840 \\[4pt]
 & Instance Counting & \begin{tabular}{@{}c@{}}Single-view total, spatially\\conditioned, and support-based counts\end{tabular} & Single & MCQ & 21,996 \\[4pt]
 & 2D Visible Grounding & \begin{tabular}{@{}c@{}}Visible 2D bounding-box localization\\from text or spatial relations\end{tabular} & Single & MCQ / BBox & 30,000 \\[4pt]
 & Occlusion \& Visibility & \begin{tabular}{@{}c@{}}Occlusion fraction, frustum\\truncation, and hidden visibility\end{tabular} & Multi & MCQ & 21,023 \\
\midrule
\multirow{5}{*}{\begin{tabular}{@{}c@{}}Multi-View\\Integration \&\\Perspective (23.2\%)\end{tabular}}
 & Surface Correspondence & \begin{tabular}{@{}c@{}}Matching the same 3D surface\\point across viewpoints\end{tabular} & Multi & MCQ & 10,000 \\[4pt]
 & Multi-View Layout & \begin{tabular}{@{}c@{}}Occluded layout inference, top-down\\shape, and cross-view object union\end{tabular} & Multi & MCQ & 17,029 \\[4pt]
 & Perspective \& Frames & \begin{tabular}{@{}c@{}}Imagined-observer frames, inter-camera\\transforms, and compass chains\end{tabular} & Single / Multi & MCQ & 88,745 \\
\midrule
\multirow{5}{*}{\begin{tabular}{@{}c@{}}Dynamic Motion\\\& Action\\Reasoning (22.0\%)\end{tabular}}
 & Camera \& Object Motion & \begin{tabular}{@{}c@{}}Camera translation, rotation, or\\orbit, plus 3D object motion\end{tabular} & Multi & MCQ & 40,787 \\[4pt]
 & Temporal Trajectory & \begin{tabular}{@{}c@{}}Chronological appearance order,\\route turns, and multi-frame counts\end{tabular} & Multi & MCQ / Num. & 20,047 \\[4pt]
 & Counterfactual Action & \begin{tabular}{@{}c@{}}Hypothetical turn or walk outcomes\\and post-relocation proximity\end{tabular} & Single / Multi & MCQ & 48,923 \\
\midrule
\textbf{Total} & \textbf{13 Families} & \begin{tabular}{@{}c@{}}\textbf{Four Balanced Spatial}\\\textbf{Capability Groups}\end{tabular} & \begin{tabular}{@{}c@{}}\textbf{Single 61.3\%}\\\textbf{Multi 38.7\%}\end{tabular} & \begin{tabular}{@{}c@{}}\textbf{MCQ 95.6\%}\\\textbf{Open 4.4\%}\end{tabular} & \textbf{500,000} \\
\bottomrule
\end{tabular}
\end{table*}

\subsection{Strictly Nested Scaling Subsets}
\label{app:scaling_subsets}

To isolate world-level scaling from repeated sampling of the same scenes in
Section~\ref{sec:exp_scaling}, we build strictly nested subsets from
$10\text{K}$ to $500\text{K}$ by greedily adding whole independent 3D worlds
that minimize chi-square template-share divergence against the full corpus.
In Table~\ref{tab:app_scaling_subsets}, moving from $10\text{K}$ to
$500\text{K}$ expands independent worlds over $25\times$ from $1{,}317$ to
$33{,}105$ and unique images from $18{,}253$ to $885{,}170$, while mean density
remains between $7.6$ and $15.1$ examples per world.
Maximum family-share deviation drops from $0.23$ percentage points at
$10\text{K}$ to at most $0.03$ percentage points from $30\text{K}$ onward, with
all 133 templates already covered by $30\text{K}$.
All training worlds remain strictly disjoint from the held-out validation split
of $1{,}795$ examples across $321$ worlds.

\begin{table}[t]
\centering
\caption{Statistics of the strictly nested whole-world scaling subsets and the disjoint held-out validation split. Every training subset satisfies $10\text{K} \subset 30\text{K} \subset 50\text{K} \subset 100\text{K} \subset 250\text{K} \subset 500\text{K}$ with zero split worlds across scales and zero world overlap against validation.}
\label{tab:app_scaling_subsets}
\footnotesize
\setlength{\tabcolsep}{7pt}
\begin{tabular}{ccccc}
\toprule
Dataset Split & \begin{tabular}{@{}c@{}}Independent\\Worlds\end{tabular} & \begin{tabular}{@{}c@{}}Mean\\Ex.\,/\,World\end{tabular} & \begin{tabular}{@{}c@{}}Unique\\Images\end{tabular} & \begin{tabular}{@{}c@{}}Max Family\\Err.\ (pp)\end{tabular} \\
\midrule
Game-10K & 1,317 & 7.6 & 18,253 & 0.23 \\
Game-30K & 2,684 & 11.2 & 53,535 & 0.02 \\
Game-50K & 5,436 & 9.2 & 90,705 & 0.03 \\
Game-100K & 9,401 & 10.6 & 178,980 & 0.03 \\
Game-250K & 20,527 & 12.2 & 445,534 & 0.01 \\
Game-500K (Full) & 33,105 & 15.1 & 885,170 & 0.00 \\
\midrule
Validation (1,795) & 321 & 5.6 & 3,352 & --- \\
\bottomrule
\end{tabular}
\end{table}

\subsection{Representative Game Training Examples}
\label{app:training_examples}

Tables~\ref{tab:app_examples_single} and~\ref{tab:app_examples_multi} show
verbatim training examples drawn from the 500K corpus across all four spatial
capability groups.
The six cases cover varied outdoor scenes including desert riverbanks, coastal
mesas, birch forests, and open courtyards, illustrating text-only queries,
numbered visual marks, colored-box prompts, and open-ended 2D bounding-box
localization.

\section{Training and Evaluation Protocol}
\label{app:train_eval}

\subsection{Training Configuration}
\label{app:train_config}

Except where explicitly varied in the visual-freezing ablation of
Section~\ref{sec:exp_ablation}, we freeze both the vision encoder and
multimodal projector and fine-tune only the language backbone for one epoch in
\texttt{bfloat16} across main 500K training, data scaling, MindCube
augmentation, SAT complementarity, and all other ablations.
Optimization uses AdamW with a cosine schedule, $3\%$ linear warmup, peak
learning rate $2\times 10^{-5}$, zero weight decay, gradient clipping at $1.0$,
and global batch size $128$, with cross-entropy loss computed only on target
answer tokens.
By default, training sets an image pixel budget of $262{,}144$ pixels,
preserving native $640 \times 360$ game frames without downsampling.
Full one-epoch training on 500K examples runs $3{,}907$ optimizer steps.

\subsection{Benchmark Evaluation Details}
\label{app:eval_details}

All models, including every external baseline, are evaluated deterministically
with greedy decoding at temperature $0$ in direct non-thinking mode, using each
benchmark's official prompt template, native image resolution, and official
answer parser, with MindCube applying its official $480 \times 480$ pixel cap.
Evaluation covers $8{,}002$ circular-permuted queries across $4{,}001$ pairs on
SAT-Synth, $300$ queries across $150$ pairs on SAT-Real, $1{,}050$ queries on
MindCube's official evaluation split chosen to avoid overlap with MindCube
training, $1{,}000$ queries on MMSI-Bench, and $11{,}686$ circular-permuted
queries across $5{,}157$ groups on 3DSRBench.
On BLINK, evaluation covers $814$ queries across its six spatial subtasks:
Counting, Multi-view Reasoning, Object Localization, Relative Depth, Spatial
Relation, and Visual Correspondence.
Following each benchmark's official metric, we report overall accuracy under
circular option permutation on SAT-Synth and SAT-Real, overall accuracy on
MindCube and MMSI-Bench, macro-average accuracy across the six spatial
categories on BLINK, and circular all-correct accuracy across option
permutations on 3DSRBench.
Output length caps follow each benchmark's standard budget, set to $1{,}024$
tokens on SAT-Synth, SAT-Real, and BLINK, $1{,}536$ tokens on MindCube, and
$2{,}048$ tokens on MMSI-Bench and 3DSRBench.
When a free-form BLINK response cannot be parsed directly by deterministic
string rules, we apply a frozen Qwen3.5-35B-A3B judge in text-only non-thinking
mode at temperature $0$ without providing images or ground-truth labels.
Using the official BLINK option-matching prompt, the judge maps each response
to one valid option letter or assigns \texttt{(Z)} to refusals and unmatchable
answers.

\section{Complementarity Analysis on Unfiltered SAT Training Data}
\label{app:sat_unfiltered}

Visual inspection of the public SAT training split prior to the experiments in
Section~\ref{sec:exp_sat} identified $6{,}800$ two-frame egocentric lateral
camera-motion items whose left-versus-right ground-truth labels contain
mixed-sign inconsistencies.
To avoid letting these contradictory annotations depress the pure simulator
baseline in Table~\ref{tab:sat_complementarity}, our main-text experiments
remove only those $6{,}800$ verified rows while keeping all remaining SAT and
game examples unchanged.
Table~\ref{tab:app_sat_raw} reports the paired comparison trained on the
unfiltered public split retaining all $6{,}800$ rows under the same training
and evaluation protocol.

\begin{table*}[t]
\centering
\caption{Complementarity on Qwen3-VL-8B-Instruct using the unfiltered public SAT training split retaining all 6,800 mixed-sign lateral-motion rows (SAT-Raw) vs.\ the cleaned main-text split (SAT-Clean, reported in Table~\ref{tab:sat_complementarity}). Half-split (Half + Half) and full-pooling (Full + Full) mixtures pair the corresponding SAT split with identical Game subsets. \textbf{Bold} and \underline{underline} denote the best and second-best scores per column.}
\label{tab:app_sat_raw}
\footnotesize
\setlength{\tabcolsep}{4.5pt}
\begin{tabular}{cccccccc}
\toprule
 & SAT-Real & \multicolumn{6}{c}{SAT-Synth} \\
\cmidrule(lr){2-2}\cmidrule(lr){3-8}
Training Data & Overall$\uparrow$ & EgoM$\uparrow$ & ObjM$\uparrow$ & EgoAct$\uparrow$ & GoalAim$\uparrow$ & Pers$\uparrow$ & Overall$\uparrow$ \\
\midrule
Untuned Base & 70.3 & 88.5 & 63.1 & 58.0 & 78.4 & 26.0 & 60.5 \\
Game Only & 75.3 & 94.6 & 69.2 & 86.5 & 97.5 & 92.8 & 87.9 \\
\midrule
\multicolumn{8}{c}{\textit{Unfiltered Public SAT Split}} \\
SAT-Raw (Full) & 52.0 & 29.7 & 90.6 & 96.0 & 99.2 & 99.5 & 85.6 \\
SAT-Raw (Half) + Game (Half) & 75.0 & 99.7 & 90.6 & 95.4 & \underline{99.3} & \underline{99.9} & 96.8 \\
SAT-Raw (Full) + Game (Full) & \underline{79.7} & \textbf{100.0} & \underline{95.1} & 95.8 & 99.1 & 99.6 & \underline{97.6} \\
\midrule
\multicolumn{8}{c}{\textit{Cleaned SAT Split from Main Paper}} \\
SAT-Clean (Full) & 67.3 & \textbf{100.0} & 94.8 & \textbf{96.4} & \textbf{99.4} & 99.6 & \textbf{97.8} \\
SAT-Clean (Half) + Game (Half) & 78.3 & \textbf{100.0} & 93.6 & 95.4 & 98.7 & \textbf{100.0} & 97.2 \\
SAT-Clean (Full) + Game (Full) & \textbf{83.7} & \underline{99.8} & \textbf{95.4} & \underline{96.2} & \textbf{99.4} & 99.7 & \textbf{97.8} \\
\bottomrule
\end{tabular}
\end{table*}

Retaining all $6{,}800$ mixed-sign rows severely degrades egocentric motion in
pure SAT-Raw training, dropping SAT-Synth EgoM to $29.7\%$ and SAT-Real
egocentric movement to $43.5\%$.
This drop pulls overall accuracy down to $85.6\%$ on SAT-Synth and $52.0\%$ on
SAT-Real.
Without removing any noisy SAT rows, pairing unfiltered SAT-Raw with open-world
game data restores SAT-Synth EgoM to $99.7\%$ under half-split mixing and
$100.0\%$ under full pooling, and brings SAT-Real egocentric movement back to
$100.0\%$.
Under half-split mixing, overall SAT-Real rises by $23.0$ pp over pure SAT-Raw
to $75.0\%$, nearly matching pure game training at $75.3\%$ and lifting
SAT-Synth from $87.9\%$ to $96.8\%$.
Full pooling raises SAT-Real further to $79.7\%$, ahead of pure SAT-Raw by
$27.7$ pp and pure game training by $4.3$ pp, with $97.6\%$ on SAT-Synth.

Comparing the unfiltered and cleaned regimes clarifies the role of both data
sources.
Removing the $6{,}800$ inconsistent rows restores pure SAT-Synth EgoM to
$100.0\%$ and lifts pure SAT-Real to $67.3\%$.
Even after this cleanup, pure simulator training trails the $70.3\%$ untuned
base on SAT-Real and falls far short of the cleaned joint mixtures at $78.3\%$
and $83.7\%$, showing that the complementarity in Section~\ref{sec:exp_sat}
comes from scene and viewpoint diversity rather than label repair.
In addition, exact 3D game supervision substantially mitigates contradictory
motion annotations when external data remain unfiltered, recovering egocentric
motion to $99.7\%$--$100.0\%$.
Cleaning those rows still adds another $3.3$ to $4.0$ pp on overall SAT-Real,
indicating that clean external annotations and open-world geometric diversity
reinforce each other.

\section{Limitations}
\label{app:limitations}

This work has three main limitations.
First, game data cannot directly calibrate absolute real-world scale.
Because game worlds use block units and stylized proportions rather than
physical meters and real camera intrinsics, pure game supervision transfers
relative geometry, orientation, and motion direction well, yet cannot estimate
real-world distances in meters or physical object sizes.
Second, both training and evaluation remain offline and passive.
Even though the data engine moves cameras and edits objects inside an
interactive 3D world, the model answers from pre-recorded images and fixed
sequences rather than choosing viewpoints or moving around occluders to collect
new visual evidence.
Finally, our experiments use a single voxel game, Minecraft, so we do not test
continuous-mesh game engines or multi-game training mixtures.

\begin{table*}[t]
\centering
\caption{Representative single-view training examples from the 500K open-world spatial corpus covering Intrinsic Orientation, Relative Depth \& Distance with colored visual prompts, and open-ended 2D Visible Grounding.}
\label{tab:app_examples_single}
\footnotesize
\begin{tabular}{|p{\dimexpr\textwidth-2\tabcolsep-2\arrayrulewidth\relax}|}
\hline
\rule{0pt}{10pt}\textbf{3D Spatial Relations \& Orientation: Intrinsic Orientation (Single-View MCQ)} \\[2pt]
{\centering
\includegraphics[width=0.44\textwidth]{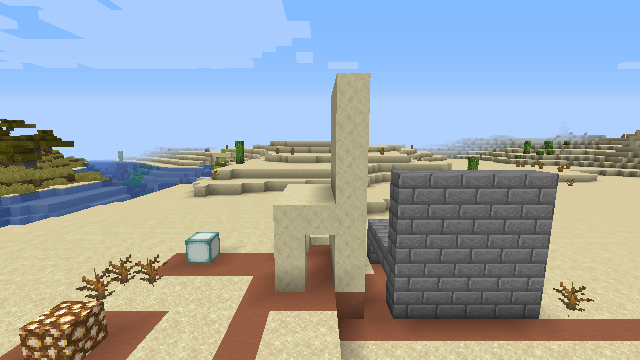}\\[1pt]
{\scriptsize \textbf{Single View (Desert Riverbank)}}\par}
\vspace{2pt}
\textbf{Question:} Look at the 3D orientations of the chairs. Are they all facing the same or similar directions, or very different directions? \texttt{(A) same or similar directions}\quad\texttt{(B) very different directions} Answer with the option letter. \\
\textbf{Target answer:} \texttt{B} \\[3pt]
\hline
\rule{0pt}{10pt}\textbf{Metric Perception, Grounding \& Visibility: Relative Depth \& Distance (Visual-Prompted MCQ)} \\[2pt]
{\centering
\includegraphics[width=0.44\textwidth]{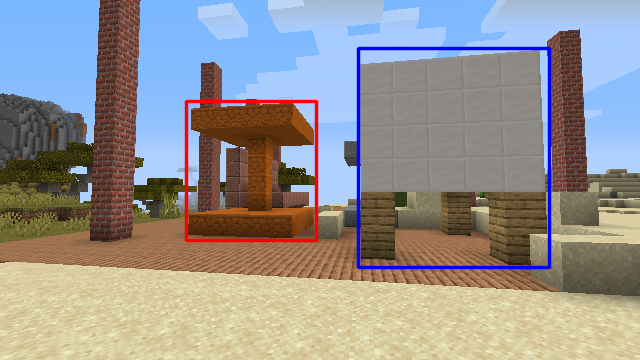}\\[1pt]
{\scriptsize \textbf{Single View with Non-Overlapping Colored Prompts (Red Box vs.\ Blue Box)}}\par}
\vspace{2pt}
\textbf{Question:} Measured from the camera to the center of each object's 3D bounding box aligned with the block grid, which object is closer to the camera, the pedestal (highlighted by a red box) or the armchair (highlighted by a blue box)? \texttt{(A) pedestal}\quad\texttt{(B) armchair} Answer with the option letter. \\
\textbf{Target answer:} \texttt{B} \\[3pt]
\hline
\rule{0pt}{10pt}\textbf{Metric Perception, Grounding \& Visibility: 2D Visible Grounding (Open-Ended Bounding Box)} \\[2pt]
{\centering
\includegraphics[width=0.44\textwidth]{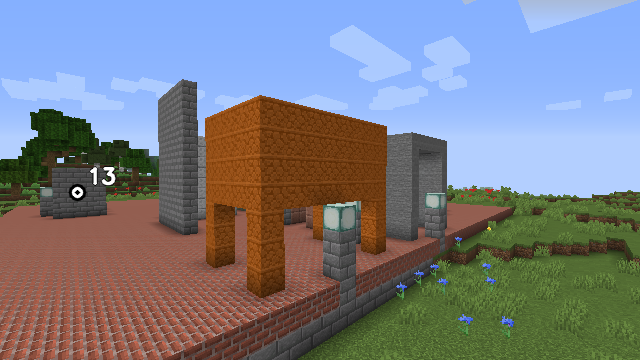}\\[1pt]
{\scriptsize \textbf{Single View (Sunlit Brick Terrace \& Meadow)}}\par}
\vspace{2pt}
\textbf{Question:} Whichever of the raised planter on legs and the object marked 13 has its center closer to the camera: output its visible bounding box in normalized \texttt{[x1,y1,x2,y2]} coordinates, with top-left \texttt{[0,0]} and bottom-right \texttt{[1,1]}. \\
\textbf{Target answer:} \texttt{[0.32, 0.264, 0.605, 0.828]} \\[3pt]
\hline
\end{tabular}
\end{table*}

\begin{table*}[t]
\centering
\caption{Representative multi-view and dynamic training examples from the 500K open-world spatial corpus covering Surface Correspondence, dynamic Camera \& Object Motion, and Counterfactual Action reasoning.}
\label{tab:app_examples_multi}
\footnotesize
\begin{tabular}{|p{\dimexpr\textwidth-2\tabcolsep-2\arrayrulewidth\relax}|}
\hline
\rule{0pt}{10pt}\textbf{Multi-View Integration \& Perspective: Surface Correspondence (Open Courtyard)} \\[2pt]
{\centering
\begin{tabular}{@{}cc@{}}
\includegraphics[width=0.41\textwidth]{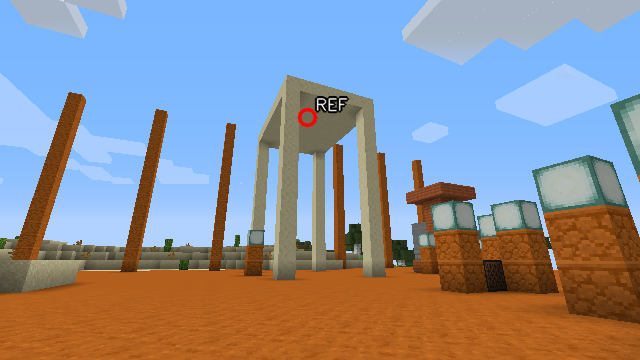} &
\includegraphics[width=0.41\textwidth]{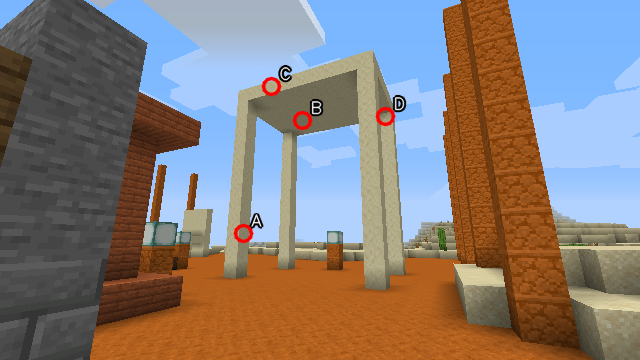} \\
{\scriptsize \textbf{View 1 (Reference Mark \texttt{REF})}} & {\scriptsize \textbf{View 2 (Candidate Marks \texttt{A}--\texttt{D})}}
\end{tabular}\par}
\vspace{2pt}
\textbf{Question:} In the first image, \texttt{REF} marks a point on a surface. Which of the marked points in the second image shows the same 3D surface point? Select from the following choices. \texttt{(A) Point B}\quad\texttt{(B) Point D}\quad\texttt{(C) Point A}\quad\texttt{(D) Point C} Answer with the option letter. \\
\textbf{Target answer:} \texttt{A} \\[2pt]
\hline
\rule{0pt}{10pt}\textbf{Dynamic Motion \& Action Reasoning: Camera \& Object Motion (Birch-Forest Courtyard)} \\[2pt]
{\centering
\begin{tabular}{@{}cc@{}}
\includegraphics[width=0.41\textwidth]{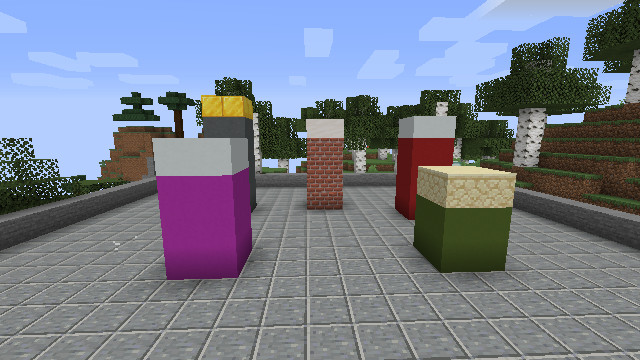} &
\includegraphics[width=0.41\textwidth]{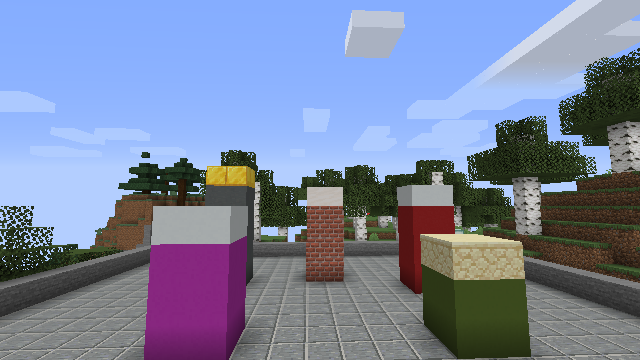} \\
{\scriptsize \textbf{Frame 1 (Motion Start)}} & {\scriptsize \textbf{Frame 2 (Motion End)}}
\end{tabular}\par}
\vspace{2pt}
\textbf{Question:} The scene is static and the camera stays at the exact same position. In which direction did the camera rotate from Image 1 to Image 2? \texttt{A: Right}\quad\texttt{B: Down}\quad\texttt{C: Up}\quad\texttt{D: Left} Answer with the option's letter from the given choices directly. \\
\textbf{Target answer:} \texttt{C} \\[2pt]
\hline
\rule{0pt}{10pt}\textbf{Dynamic Motion \& Action Reasoning: Counterfactual Action (Coastal Mesa Terrace)} \\[2pt]
{\centering
\begin{tabular}{@{}cc@{}}
\includegraphics[width=0.41\textwidth]{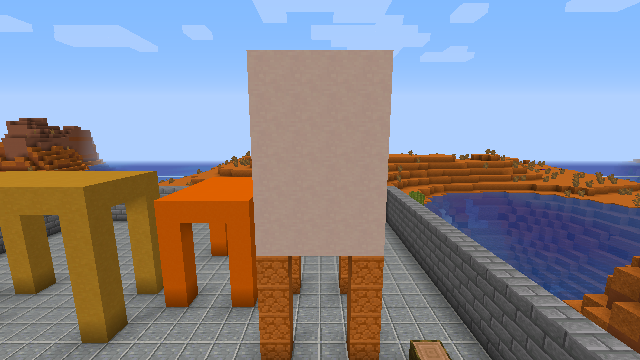} &
\includegraphics[width=0.41\textwidth]{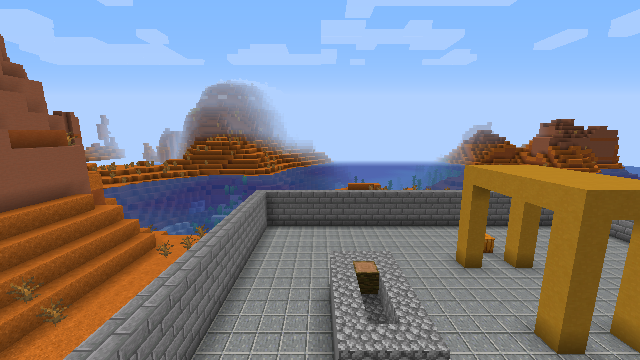} \\
{\scriptsize \textbf{View 1 ($0^\circ$)}} & {\scriptsize \textbf{View 2 ($90^\circ$ Left Turn)}}
\end{tabular}\par}
\vspace{2pt}
\textbf{Question:} These 2 images were taken from one camera position: each image after the first was taken after turning the camera 90 degrees to the left from the previous one. If you stand at that spot facing the direction of image 2 and turn 180 degrees around, which object is behind you? \texttt{(A) high-back chair}\quad\texttt{(B) open container} Answer with the option letter. \\
\textbf{Target answer:} \texttt{B} \\[2pt]
\hline
\end{tabular}
\end{table*}

\end{document}